\documentclass[conference,a4paper]{IEEEtran}
\IEEEoverridecommandlockouts

\usepackage[utf8]{inputenc}
\usepackage{cite}
\usepackage{amsmath,amssymb,amsfonts}
\usepackage{algorithmic}
\usepackage{graphicx}
\usepackage{tikz}
\usetikzlibrary{arrows.meta,positioning,calc,shapes.geometric,shapes.misc,fit,backgrounds,decorations.pathreplacing,angles,quotes}
\usepackage{textcomp}
\usepackage{xcolor}
\usepackage{url}
\usepackage[htt]{hyphenat}
\usepackage{bm}
\def\BibTeX{{\rm B\kern-.05em{\sc i\kern-.025em b}\kern-.08em
    T\kern-.1667em\lower.7ex\hbox{E}\kern-.125emX}}
\begin{document}

\title{QR Code Relocalization of Mobile Robots in 2D LiDAR Maps Using Depth-Based SVD Plane Normal Estimation}

\author{\IEEEauthorblockN{1\textsuperscript{st} Manoj Manohar Karnekar}
\IEEEauthorblockA{\textit{Physics, Robotics} \\
\textit{IIT Madras}\\
Chennai, India \\
ph20d029@smail.iitm.ac.in}
\and
\IEEEauthorblockN{2\textsuperscript{nd} Gautham Ramkumar}
\IEEEauthorblockA{\textit{Robotics and Automation} \\
\textit{Sri Ramakrishna Engineering College}\\
Coimbatore, India \\
gauthamramkumar.2110013@srec.ac.in}
}

\maketitle

\emergencystretch=1.5em
\setlength{\textfloatsep}{8pt plus 2pt minus 2pt}
\setlength{\floatsep}{8pt plus 2pt minus 2pt}
\setlength{\intextsep}{8pt plus 2pt minus 2pt}
\setlength{\abovedisplayskip}{5pt plus 2pt minus 2pt}
\setlength{\belowdisplayskip}{5pt plus 2pt minus 2pt}
\setlength{\abovedisplayshortskip}{3pt}
\setlength{\belowdisplayshortskip}{3pt}

\begin{abstract}
Mobile robots in large indoor facilities lose their pose after power cycling, repositioning, or odometry drift, and AMCL reconverges slowly in symmetric airport corridors.
This paper recovers it in a pre-built 2D LiDAR map from a wall-mounted QR code viewed by an Intel RealSense D435i RGB-D camera.
Nine QR feature pixels are deprojected to 3D using the factory-calibrated depth intrinsics reported by the sensor, with a three-direction diagonal spiral search covering depth holes at QR boundaries.
Singular Value Decomposition of the point set yields the QR plane normal and atan2 the heading.
Reading the heading from a direction in the point set rather than from image reprojection frees it of the marker's metric size and of the two-fold planar ambiguity that affects PnP on small targets.
A supervised pass registers the QR map-frame pose; at runtime it gives the robot pose, published on \texttt{/initialpose} to reset AMCL's particle filter without navigation stack changes.
In airport terminal deployment on a retrofitted Tennant T7 scrubber, range error stayed under 15 mm across the recommended 0.3--3.0 m envelope, with every trial converging and 60--120 ms latency on a Raspberry Pi 4.
A released Monte Carlo evaluation over 2000 trials per condition gives the full error distributions and a monocular PnP baseline.
\end{abstract}


\section{Introduction}
\label{sec:introduction}

Despite rapid progress in indoor localization, recovering a mobile robot's pose in a pre-built occupancy grid after power cycling, manual repositioning or extended odometry drift remains difficult in large facilities such as airport terminals. Adaptive Monte Carlo Localization (AMCL), the particle filter used by the ROS2 Nav2 stack, converges over time given sufficient LiDAR observations and robot motion~\cite{b1}. In the symmetric corridors typical of repetitive airport layouts, however, the likelihood function admits several competing hypotheses and initial convergence becomes slow or unreliable~\cite{b2}.

Several solutions to the global localization problem exist. Monte Carlo localization scatters particles uniformly across the map and waits for them to converge, which can take minutes of active exploration~\cite{b3}. Visual place recognition matches camera images against a database, but depends on stable scene appearance and is computationally expensive in real time~\cite{b4}. Fiducial marker systems such as AprilTag and ArUco offer a lightweight alternative with monocular or stereo cameras: the marker encodes identity, and its known geometry supports PnP-based pose estimation~\cite{b5},\cite{b6}. These methods depend on accurate intrinsic calibration and on the marker's metric size, and they grow sensitive to corner-localization noise at longer distances.

This paper presents a relocalization method for ROS2 mobile robots based on wall-mounted QR codes viewed by an Intel RealSense D435i RGB-D camera. Rather than solving the Perspective-n-Point problem, the system deprojects the detected QR feature pixels into 3D using the depth intrinsics and fits a plane to the resulting point set by Singular Value Decomposition (SVD); the wall normal alone yields the robot heading relative to the QR plane. Operation is two-phase: a supervised setup pass records the QR map-frame pose from the robot's own TF tree, after which autonomous relocalization reads that stored pose, computes the robot pose and injects it into AMCL through the \texttt{/initialpose} topic.

The major contributions are the following.
First, an SVD-based heading estimator that derives the robot's heading from the deprojected point set of a planar QR code rather than from a PnP solution, and which is therefore free of the planar pose ambiguity inherent in monocular fiducial pose estimation~\cite{b7} and independent of the marker's metric size.
Deprojection uses the factory focal lengths and principal point the RealSense SDK reports for the active stream, so intrinsics are read from the device at runtime and no per-site calibration is performed, and Section~\ref{sec:rationale} shows the heading is far less sensitive to error in them than a PnP solution is.
Second, a spiral depth hole-filling strategy to cope with invalid depth values at the edge regions of the QR code, which is a common artifact of active stereo depth sensors.
Third, a two-phase register-then-relocalize architecture, which requires no QR pose calibration at runtime.
Fourth, a complete ROS2 integration pipeline that injects the computed pose into AMCL through its standard \texttt{/initialpose} interface, allowing deployment on existing Nav2 robots without stack changes.
Fifth, a reproducible evaluation harness that exercises the deployed geometry against exact ground truth, yielding full error distributions and a like-for-like PnP baseline.
The system has been deployed on retrofitted Tennant T7 floor scrubbers in an airport terminal.
The implementation and the evaluation harness are publicly available at \url{https://github.com/manojkarnekar/cam_localization}.

\section{Related Work}
\label{sec:related}

\subsection{Marker-Based Robot Localization}

Fiducial markers are widely used for robot pose estimation. The AprilTag family provides an optimized detection and identification pipeline tolerant of motion blur and occlusion~\cite{b5}, and OpenCV's ArUco markers offer comparable capability~\cite{b6}. Both recover six-DOF pose through PnP, which requires camera intrinsics and known marker dimensions~\cite{b8}. QR codes carry higher data density but see less use for pose estimation, since libraries such as ZBar ship no pose solver~\cite{b9}; recent work applies them to indoor localization in warehouse and retail settings through monocular geometry or known-size constraints~\cite{b10}.

\subsection{AMCL and Initial Pose Recovery}

AMCL uses the KLD-sampling variant of Monte Carlo localization, adapting the particle count to the complexity of the distribution~\cite{b11}. It assumes a reasonable initial estimate; without one, particles must be scattered uniformly and global convergence takes considerably longer~\cite{b1}. Nav2 exposes the \texttt{/initialpose} topic for injecting a pose from an external source, usually a human operator in RViz~\cite{b12}. Ceiling-mounted cameras~\cite{b13}, UWB beacons~\cite{b14} and Wi-Fi fingerprinting~\cite{b15} have all been tried for automatic injection, while depth-camera QR detection has received little attention.

\subsection{Plane Fitting and Depth Boundary Artifacts}

Plane fitting from RGB-D point clouds is well studied. RANSAC tolerates outliers but requires tuning the iteration count~\cite{b16}, whereas SVD-based approaches decompose the mean-centered point matrix and take the plane normal as the singular vector of smallest singular value~\cite{b17}, which is deterministic and efficient for small point sets with a high inlier ratio. PCA, algebraically equivalent to SVD on the covariance matrix, has been applied to indoor wall and floor detection~\cite{b18}.

Depth cameras including the RealSense D400 series exhibit systematic errors at object boundaries, caused by occlusion of the infrared pattern and stereo matching failure~\cite{b19}. This is acute for small planar targets, whose corners and edges are precisely the features of interest. Prior work fills such holes with bilateral filtering~\cite{b20}, temporal averaging~\cite{b21} or nearest-neighbor interpolation~\cite{b22}. The spiral search used here instead takes the minimum valid depth in the local neighborhood, favoring the foreground surface over background leakage.

\section{Methodology}
\label{sec:methodology}

\subsection{System Overview}
\label{sec:overview}

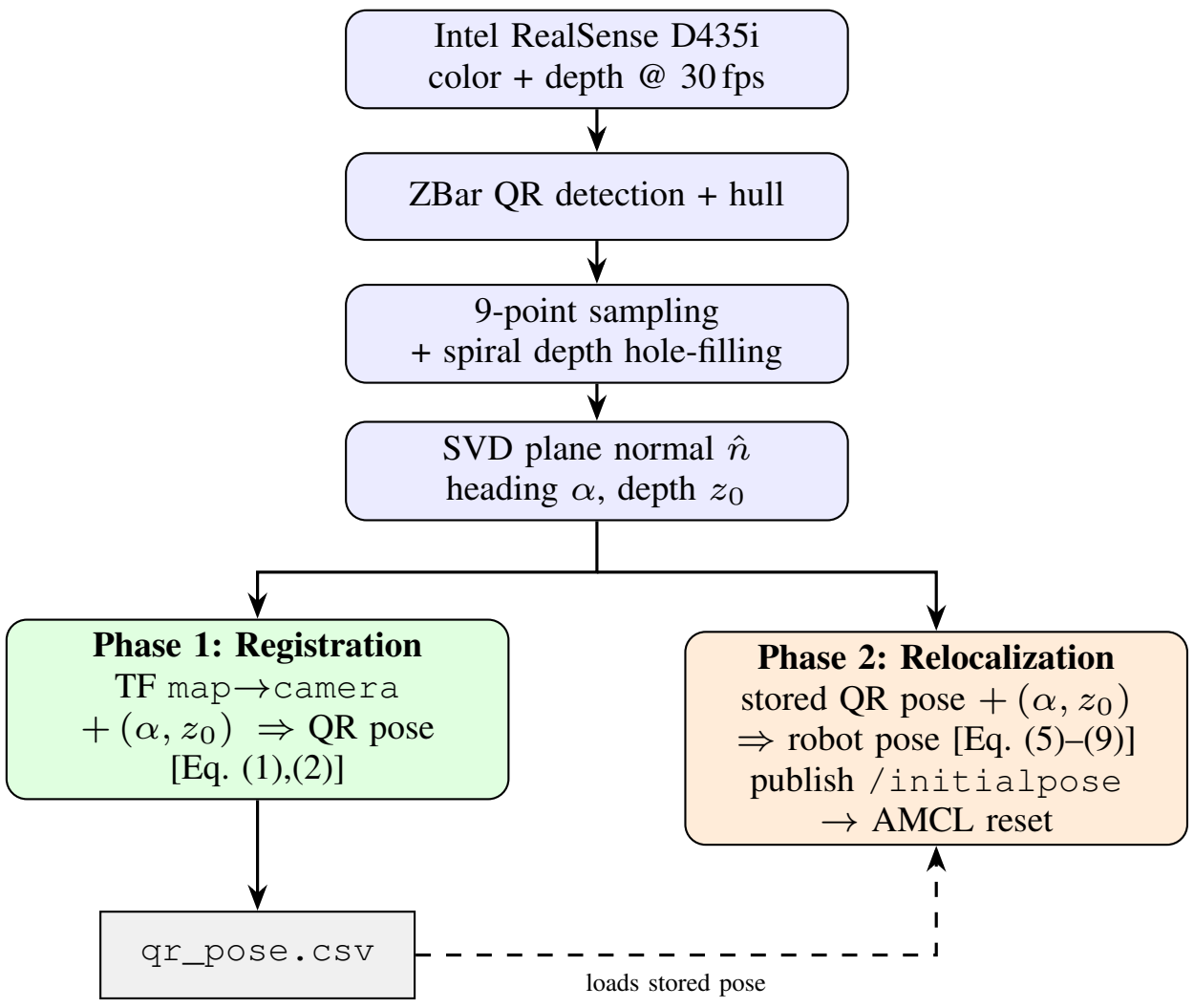
\begin{figure}[htbp]
\centerline{
\begin{tikzpicture}[
  font=\scriptsize,
  block/.style={draw,rounded corners,align=center,minimum height=6mm,inner sep=2.5pt,text width=33mm},
  io/.style={draw,fill=black!6,align=center,minimum height=6mm,inner sep=2.5pt,text width=20mm},
  arr/.style={-{Stealth[length=1.8mm]},semithick}
]
\node[block,fill=blue!8] (cam) at (0,0) {Intel RealSense D435i\\ color + depth @ 30\,fps};
\node[block,fill=blue!8] (zbar) at (0,-0.95) {ZBar QR detection + hull};
\node[block,fill=blue!8] (samp) at (0,-1.90) {9-point sampling\\ + spiral depth hole-filling};
\node[block,fill=blue!8] (svd) at (0,-2.85) {SVD plane normal $\hat{n}$\\ heading $\alpha$, depth $z_0$};
\foreach \a/\b in {cam/zbar,zbar/samp,samp/svd} \draw[arr] (\a)--(\b);
\node[block,fill=green!12] (reg) at (-2.35,-4.5)
  {\textbf{Phase~1: Registration}\\ TF \texttt{map}$\to$\texttt{camera}\\ $+\,(\alpha,z_0)\Rightarrow$ QR pose\\ {[Eq.~\eqref{eq:reg_x},\eqref{eq:reg_y}]}};
\node[io] (csv) at (-2.35,-6.2) {\texttt{qr\_pose.csv}};
\node[block,fill=orange!15] (tr) at (2.35,-4.7)
  {\textbf{Phase~2: Relocalization}\\ stored QR pose $+\,(\alpha,z_0)$\\ $\Rightarrow$ robot pose [Eq.~\eqref{eq:tx}--\eqref{eq:ymap}]\\ publish \texttt{/initialpose}\\ $\to$ AMCL reset};
\draw[arr] (svd.south) -- (0,-3.55) -| (reg.north);
\draw[arr] (0,-3.55) -| (tr.north);
\draw[arr] (reg)--(csv);
\draw[arr,dashed] (csv.east) -| (tr.south)
  node[pos=0.25,below,font=\tiny]{loads stored pose};
\end{tikzpicture}
}
\caption{Two-phase system architecture. Phase~1 (registration) records the QR code map-frame pose via TF lookup and writes it to CSV. Phase~2 (relocalization) reads the stored pose, computes the robot position, and publishes to \texttt{/initialpose}.}
\label{fig:system}
\end{figure}

The system runs in two phases (Fig.~\ref{fig:system}) as two ROS2 nodes in the \texttt{realsense\_pc} package. Both talk to the D435i directly through the \texttt{librealsense2} SDK rather than the ROS2 wrapper, to reduce latency, and stream synchronized color and depth at 30 fps. The phases share the same detection, deprojection and SVD plane-fitting pipeline, differing only in how the resulting pose is used.


\subsection{Design Rationale: Depth Plane Fitting versus PnP}
\label{sec:rationale}

Conventional fiducial pipelines recover the full six degree of freedom marker pose from the marker's known metric size and the camera intrinsics by solving the Perspective-n-Point (PnP) problem~\cite{b5},\cite{b6},\cite{b8}.
For the present application, which needs only the planar pose $(x, y, \theta)$ of a ground robot, PnP recovers more than is required and is fragile on a small planar target.
When all feature points lie in a plane, the PnP solution carries a well-known rotational ambiguity in which two distinct orientations reproduce the same image projection; under image noise the estimator can select the wrong branch, producing large heading errors that are hard to detect downstream~\cite{b7}.
The two solutions lie closest together precisely in the regime of interest here, a small marker viewed near fronto-parallel at modest range, which is where the choice between them is least stable.
PnP also propagates corner-localization error into orientation through the intrinsics, so heading accuracy is tied to both calibration quality and sub-pixel corner refinement.

To overcome these problems, the proposed approach takes advantage of the metric depth already provided by the RGB-D sensor.
Each sampled pixel is deprojected to a metric 3D point and the orientation of the wall is obtained by fitting a plane to that point set by SVD.
Because the heading is read directly from the plane normal, it does not depend on the marker's metric size, and it is invariant to the planar pose ambiguity: the fitted normal is unique up to sign, and the sign cancels in the heading convention of Section~\ref{sec:svd}.
The fit also averages depth noise over every accepted point rather than resting on a few corners.

The role of the intrinsics deserves a precise statement, since it is what separates the approach from PnP.
Equation~\eqref{eq:deproject} uses $f_x$, $f_y$, $c_x$ and $c_y$ as reported by the SDK, so the difference lies in sensitivity rather than in dependence, and it is a large one: a relative focal error $\epsilon$ scales the deprojected lateral coordinates by $1+\epsilon$ while leaving depth untouched, tilting the fitted normal by only about $\epsilon \sin(2\alpha)/2$ radians.
That vanishes at fronto-parallel incidence and stays well below a degree for the few-percent errors typical of factory calibration, whereas a PnP range estimate is directly proportional to both the assumed focal length and the assumed marker size.
Markers can therefore be resized or reprinted at a site without recalibration.

The design trades peak angular precision for robustness, which suits the task.
Heading precision scales with the ratio of depth noise to marker extent, holding to a few degrees across the working range with a 15 cm marker and depth filtering enabled, and it is bounded and well behaved: there is no branch to select and no configuration in which the estimate jumps to a distant wrong answer.
Table~\ref{tab:compare} summarizes the differences and Section~\ref{sec:simulation} quantifies them.

\begin{table}[htbp]
\caption{Monocular PnP Fiducials vs.\ Proposed Depth-SVD}
\begin{center}
\footnotesize
\begin{tabular}{|p{3.1cm}|c|c|}
\hline
\textbf{Property} & \textbf{PnP} & \textbf{Ours} \\
\hline
Camera intrinsics & required & factory values \\
\hline
Sensitivity to focal error & first order & second order \\
\hline
Known marker metric size & required & not required \\
\hline
Heading source & reprojection & plane normal \\
\hline
Planar pose ambiguity~\cite{b7} & present & absent \\
\hline
Corner-pixel noise & amplified & averaged \\
\hline
\end{tabular}
\label{tab:compare}
\end{center}
\end{table}

\subsection{QR Pose Registration (Phase~1)}
\label{sec:registration}

Each wall-mounted QR code is registered in the map frame before autonomous operation. The registration node (\texttt{qr\_scan}) runs with the robot placed manually so the code is in view and its own pose is known to AMCL. A TF lookup of \texttt{map}~$\rightarrow$~\texttt{camera} gives the camera position $(p_x, p_y)$ and orientation quaternion, while the detection and SVD pipeline gives the code's distance in front of the camera $z_0$, its lateral offset $x_0$, and the heading $\alpha$ from the plane normal. The lookup must resolve the camera frame rather than the robot base, since $z_0$ and $x_0$ are measured from the camera.

The QR code map-frame pose is computed by rotating the camera-relative measurement by the robot yaw $\psi$:

\begin{equation}
x_{qr} = z_0 \cos(\psi) - x_0 \sin(\psi) + p_x
\label{eq:reg_x}
\end{equation}

\begin{equation}
y_{qr} = z_0 \sin(\psi) + x_0 \cos(\psi) + p_y
\label{eq:reg_y}
\end{equation}

Orientation is stored as the quaternion for $\psi + (180^\circ + \alpha)\pi/180$, and the pose is written to \texttt{qr\_pose.csv}. Registration runs once per code, at site setup.

\subsection{QR Code Detection and Pixel Extraction}
\label{sec:detection}

QR code detection is achieved with the ZBar \texttt{ImageScanner} with only QR symbology enabled, and all other barcode types disabled. The input color frame is converted to grayscale and scanned. ZBar returns a set of boundary pixel coordinates for each QR symbol it detects. If more than four boundary points are returned, OpenCV \texttt{convexHull} reduces them to the convex boundary; otherwise the returned points are used as is. Let the four hull vertices be denoted $h_0, h_1, h_2, h_3$ in the order returned by ZBar.

\begin{figure}[htbp]
\centerline{\resizebox{0.80\columnwidth}{!}{
\begin{tikzpicture}[font=\scriptsize,scale=1.0,
  pt/.style={circle,draw=black,minimum size=3.2mm,inner sep=0pt,font=\tiny},
  idx/.style={font=\tiny,inner sep=1pt}]
\fill[black!4] (0,0) rectangle (4,4);
\draw[thick] (0,0) rectangle (4,4);
\foreach \fx/\fy in {0.15/2.95, 2.95/2.95, 0.15/0.15}{
  \fill[black] (\fx,\fy) rectangle (\fx+0.9,\fy+0.9);
  \fill[white] (\fx+0.15,\fy+0.15) rectangle (\fx+0.75,\fy+0.75);
  \fill[black] (\fx+0.3,\fy+0.3) rectangle (\fx+0.6,\fy+0.6);}
\foreach \mx/\my in {2.4/0.3,2.7/0.6,3.3/0.3,3.6/0.9,2.4/1.2,3.0/1.5,1.5/2.7,2.1/3.3,3.3/2.7,1.2/3.3,2.7/2.1,1.8/1.2,1.2/0.6}
  \fill[black] (\mx,\my) rectangle (\mx+0.3,\my+0.3);
\node[pt,fill=red!75] (p0) at (2,2) {0};
\node[pt,fill=blue!65] (p1) at (0,0) {1};
\node[pt,fill=blue!65] (p2) at (4,0) {2};
\node[pt,fill=blue!65] (p3) at (4,4) {3};
\node[pt,fill=blue!65] (p4) at (0,4) {4};
\node[pt,fill=green!60!black] (p5) at (0,2) {5};
\node[pt,fill=green!60!black] (p6) at (4,2) {6};
\node[pt,fill=green!60!black] (p7) at (2,4) {7};
\node[pt,fill=green!60!black] (p8) at (2,0) {8};
\foreach \p in {p0,p7,p8} \draw[dashed,gray] (\p) circle (3.0mm);
\begin{scope}[shift={(4.5,3.4)}]
  \node[pt,fill=red!75] (l0) at (0,0) {}; \node[idx,anchor=west] at (0.25,0) {centroid (spiral)};
  \node[pt,fill=blue!65] (l1) at (0,-0.5) {}; \node[idx,anchor=west] at (0.25,-0.5) {corners (direct)};
  \node[pt,fill=green!60!black] (l2) at (0,-1.0) {}; \node[idx,anchor=west] at (0.25,-1.0) {edge mids};
  \draw[dashed,gray] (0,-1.5) circle (3.0mm); \node[idx,anchor=west] at (0.25,-1.5) {spiral search};
\end{scope}
\end{tikzpicture}
}}
\caption{Nine-point QR sampling layout. Red: centroid, spiral search. Blue: hull corners, direct deprojection. Green: edge midpoints, spiral search (indices 7, 8) or direct deprojection (indices 5, 6).}
\label{fig:sampling}
\end{figure}
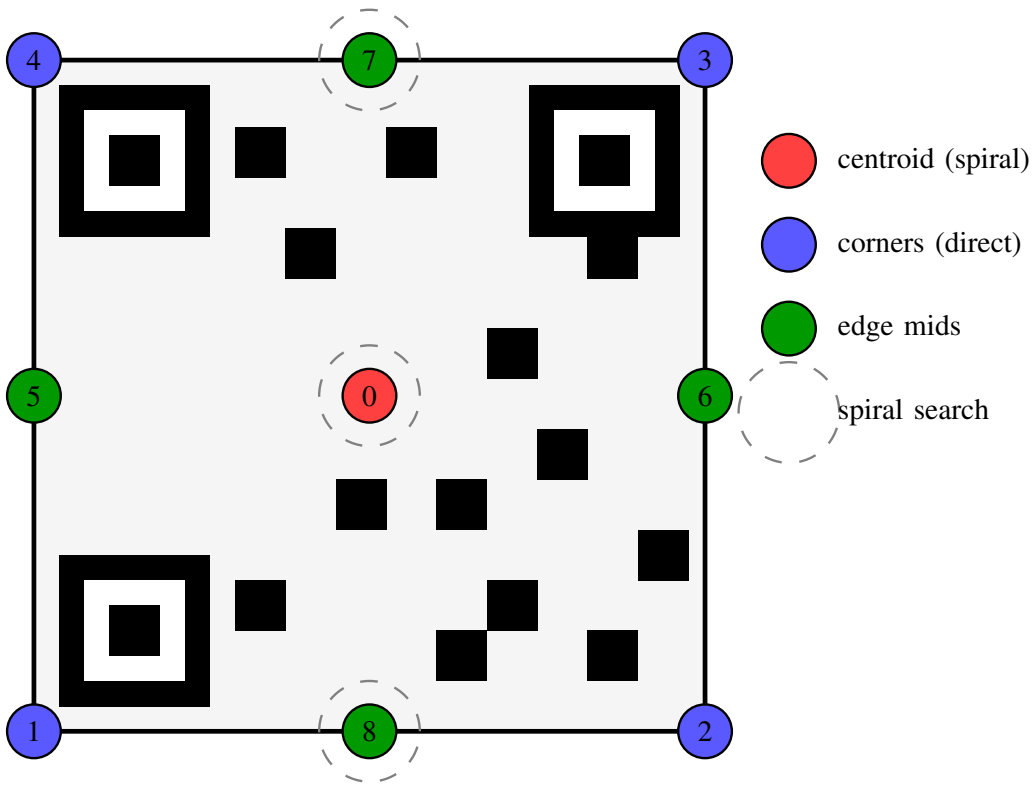

These four vertices yield the nine sample points of Fig.~\ref{fig:sampling}: the centroid $p_0 = (h_0 + h_1 + h_2 + h_3)/4$; the four hull vertices themselves, $p_1$ through $p_4$; and the four edge midpoints $p_5$ through $p_8$, each the average of two adjacent vertices, with $p_5 = (h_0+h_1)/2$ and $p_6 = (h_2+h_3)/2$ on the lateral edges and $p_7 = (h_1+h_2)/2$, $p_8 = (h_3+h_0)/2$ on the remaining pair.


\subsection{Depth Deprojection with Spiral Hole Filling}
\label{sec:spiral}

Each sample pixel is deprojected to a 3D camera-frame point. The SDK function \texttt{rs2\_deproject\_pixel\_to\_point} applies the inverse pinhole projection from the factory intrinsics ($f_x, f_y, c_x, c_y$) and the measured depth $d$:

\begin{equation}
X = \frac{(u - c_x) \cdot d}{f_x},\quad Y = \frac{(v - c_y) \cdot d}{f_y},\quad Z = d
\label{eq:deproject}
\end{equation}

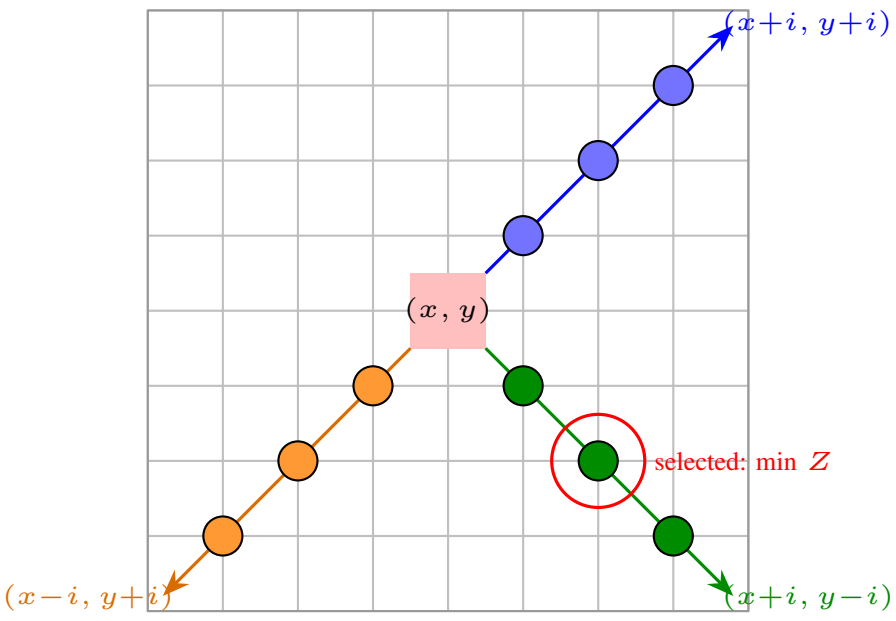
\begin{figure}[htbp]
\centerline{\resizebox{0.72\columnwidth}{!}{
\begin{tikzpicture}[font=\scriptsize,
  dot/.style={circle,draw=black,minimum size=2.6mm,inner sep=0pt},
  ray/.style={-{Stealth[length=1.8mm]},semithick}]
\draw[step=0.5,gray!50,thin] (-2,-2) grid (2,2);
\draw[gray!80] (-2,-2) rectangle (2,2);
\fill[red!25] (-0.25,-0.25) rectangle (0.25,0.25);
\node[font=\tiny] at (0,0) {$(x,y)$};
\draw[ray,blue]   (0.25,0.25)  -- (1.9,1.9);
\draw[ray,green!55!black] (0.25,-0.25) -- (1.9,-1.9);
\draw[ray,orange!85!black] (-0.25,-0.25) -- (-1.9,-1.9);
\foreach \i in {1,2,3}{
  \node[dot,fill=blue!55]        at ( 0.5*\i, 0.5*\i) {};
  \node[dot,fill=green!55!black] at ( 0.5*\i,-0.5*\i) {};
  \node[dot,fill=orange!80]      at (-0.5*\i,-0.5*\i) {};}
\draw[red,line width=0.6pt] (1.0,-1.0) circle (3.1mm);
\node[font=\tiny,red,anchor=west] at (1.25,-1.0) {selected: min $Z$};
\node[blue,font=\tiny,anchor=south west] at (1.7,1.7) {$(x{+}i,y{+}i)$};
\node[green!55!black,font=\tiny,anchor=north west] at (1.7,-1.7) {$(x{+}i,y{-}i)$};
\node[orange!85!black,font=\tiny,anchor=north east] at (-1.7,-1.7) {$(x{-}i,y{+}i)$};
\end{tikzpicture}
}}
\caption{Spiral depth search pattern showing three diagonal directions from the target pixel. The minimum valid depth across all sampled pixels is selected to favor the foreground surface.}
\label{fig:spiral}
\end{figure}

Because the sensor frequently returns zero, meaning invalid, at object edges, two strategies are used. Direct deprojection (\texttt{pixel\_to\_point\_1}) reads the depth at the pixel itself and serves the four corners and the two lateral edge midpoints (indices 1--6). The centroid and the remaining two midpoints (indices 0, 7, 8) instead use the spiral search of Fig.~\ref{fig:spiral}, which sweeps offsets $i = 0 \ldots 29$ along three diagonals, $(x{+}i, y{+}i)$, $(x{+}i, y{-}i)$ and $(x{-}i, y{+}i)$, retaining every candidate with nonzero depth and selecting the one of smallest depth. That criterion favors the foreground QR surface over background leakage at depth discontinuities. The search visits at most $3 \times 30 = 90$ pixels per sample point, so 270 depth lookups per frame.


\subsection{Outlier Filtering}
\label{sec:outlier}

Before plane fitting, each deprojected point $p_i$ ($i > 0$) is compared with the centroid depth $z_0$. A point is retained only if $|z_i - z_0| < 0.3$~m and $z_i \neq 0$, rejecting returns from surfaces well behind or in front of the QR plane. The $n$ accepted points feed the SVD; since the fit is only as well conditioned as its point set, frames leaving fewer than four are discarded rather than fitted.

\subsection{SVD-Based Plane Normal and Heading Estimation}
\label{sec:svd}

Given $n$ accepted points, the centroid $C$ is their component-wise mean, and the mean-centered matrix $R_0 \in \mathbb{R}^{n \times 3}$ of rows $p_i - C$ is decomposed as $R_0 = U \Sigma V^T$ by Eigen's Bidiagonal Divide-and-Conquer SVD. The third column of $V$, for the smallest singular value, is the unit normal $(n_x, n_y, n_z)$ of the best-fit plane.

The heading angle $\alpha$ of the robot relative to the QR code wall is extracted as:

\begin{equation}
\alpha = \mathrm{atan2}(n_z,\, n_x) \cdot \frac{180}{\pi}
\label{eq:alpha}
\end{equation}

A correction of $+90^\circ$ is applied when $\alpha < 0$ and $-90^\circ$ when $\alpha \geq 0$, mapping the raw atan2 output onto a heading convention aligned with the robot's forward axis relative to the wall. This fold is also what makes the estimate independent of the arbitrary sign of the SVD normal: negating the normal shifts the atan2 result by $180^\circ$, moving it across the branch so that the opposite correction applies and the same heading is returned.

\subsection{Map-Frame Pose Transformation (Phase~2)}
\label{sec:transform}

In autonomous mode, the relocalization node (\texttt{cv\_localization}) loads the QR code map-frame pose $(p_x, p_y)$ from \texttt{qr\_pose.csv}, and the yaw $\psi$ value (from the stored quaternion using \texttt{tf2::Matrix3x3::getRPY}). The centroid depth $z_0$, the lateral offset $x_0$ and the heading $\alpha$ are calculated using the SVD pipeline.

$t_{x1}$ is the forward offset between \texttt{base\_footprint} and the camera, and is set to 1.25 m. This is due to the physical offset between \texttt{base\_footprint} and the camera position on the D435i.

The marker's position in the \texttt{base\_footprint} frame is $(z_0 + t_{x1},\, x_0)$ in forward and lateral components. Rotating that pair by $-\alpha$ expresses it in the frame of the stored QR pose:

\begin{equation}
t_x = (z_0 + t_{x1}) \cos(-\alpha \tfrac{\pi}{180}) - x_0 \sin(-\alpha \tfrac{\pi}{180})
\label{eq:tx}
\end{equation}

\begin{equation}
t_y = (z_0 + t_{x1}) \sin(-\alpha \tfrac{\pi}{180}) + x_0 \cos(-\alpha \tfrac{\pi}{180})
\label{eq:ty}
\end{equation}

Retaining the lateral term makes Phase~2 the exact inverse of Phase~1: dropping it would place the robot on the marker normal whatever its true cross-track position, leaving a residual of exactly $|x_0|$. The released unit tests assert the round trip closes to machine precision for arbitrary $(z_0, x_0, \alpha, \psi)$.

The map-frame heading is:

\begin{equation}
\theta_{map} = \psi + (180^\circ - \alpha) \cdot \frac{\pi}{180}
\label{eq:theta}
\end{equation}

The final map-frame position is obtained by rotating the QR-relative translation by the stored QR yaw:

\begin{equation}
x_{map} = t_x \cos(\psi) - t_y \sin(\psi) + p_x
\label{eq:xmap}
\end{equation}

\begin{equation}
y_{map} = t_x \sin(\psi) + t_y \cos(\psi) + p_y
\label{eq:ymap}
\end{equation}

The sign difference in the heading formula between registration~\eqref{eq:reg_x}--\eqref{eq:reg_y} and relocalization~\eqref{eq:xmap}--\eqref{eq:ymap} reflects the inverse geometric relationship: Phase~1 uses $(180^\circ + \alpha)$ when computing the QR code orientation from the robot perspective, while Phase~2 uses $(180^\circ - \alpha)$ when computing the robot orientation from the QR code perspective. The two differ by a full turn and so denote the same heading. Phase~2 then subtracts the camera-to-\texttt{base\_footprint} offset to return the base pose, which is why registration resolves the camera frame; naming the robot base there instead displaces the recovered pose by exactly $t_{x1}$.

\subsection{AMCL Initial Pose Injection}
\label{sec:amcl}

The result is published as a \texttt{PoseWithCovarianceStamped} on \texttt{/initialpose} with a fixed covariance of $0.25$~m$^2$ in $x$ and $y$ and $0.0685$~rad$^2$ in yaw, the latter a $15^\circ$ standard deviation, commensurate with the heading spread measured in Section~\ref{sec:simulation}. A guard rejects non-finite values before publishing, preventing a bad depth read from propagating a NaN. On receipt AMCL reseeds its particles as a Gaussian about the injected pose, skipping the slow uniform global search.

\section{Results and Analysis}
\label{sec:results}

\subsection{Experimental Setup}

The system was installed on a Tennant T7 ride-on floor scrubber modified for autonomous navigation in an airport terminal, carrying a forward-facing D435i on the front lower fascia, a 2D LiDAR on the front chassis and a Raspberry Pi 4, with a camera-to-\texttt{base\_footprint} forward offset of 1.25 m. Markers of $15 \times 15$~cm were attached to walls at selected points. The 2D occupancy grid was built with \texttt{slam\_toolbox} at 0.05 m/pixel, and the stack ran on ROS2 Galactic with Nav2 AMCL.

Approximately 20 relocalization trials were carried out during development and deployment, spread across the four standoff distances of Table~\ref{tab:accuracy}. Ground truth came from tape measurement at marked reference positions, good to about $\pm 5$~mm, so Table~\ref{tab:accuracy} reports range error as the spread observed at each distance.

\subsection{Field Relocalization Accuracy}

Pose accuracy follows the D435i depth measurement, whose error grows with range, so the range error is dominated by the depth sensor.

\begin{table}[htbp]
\caption{Observed Range Error vs.\ Distance to QR Code, Field Trials%
\label{tab:accuracy}}
\begin{center}
\begin{tabular}{|c|c|c|c|}
\hline
\textbf{Distance (m)} & \textbf{Trials} & \textbf{Observed error (mm)} & \textbf{Relative (\%)} \\
\hline
2$^{*}$ & $\approx 5$ & 2--5 & 0.10--0.25 \\
\hline
3$^{*}$ & $\approx 5$ & 7--15 & 0.25--0.50 \\
\hline
4 & $\approx 5$ & 15--25 & 0.40--0.60 \\
\hline
5 & $\approx 5$ & 25--50 & 0.50--1.00 \\
\hline
\multicolumn{4}{l}{\footnotesize $^{*}$ inside the recommended 0.3--3.0 m envelope. Entries are}\\
\multicolumn{4}{l}{\footnotesize min--max over trials, against tape ground truth ($\pm 5$ mm).}\\
\end{tabular}
\end{center}
\end{table}

Inside the recommended 0.3--3.0 m envelope the observed range error stayed within 15 mm, comfortably below one cell of the 0.05 m/pixel map.
The 4 m and 5 m rows deliberately reach past that envelope to characterize how the estimate degrades outside it, which is why measurements appear beyond the recommended maximum.
Heading degrades somewhat faster, since the marker subtends a fixed physical extent while depth noise grows with range.
Every trial converged without repeat attempt or manual intervention and was accepted by AMCL; by the rule of three this bounds the per-attempt failure rate below 15\% at 95\% confidence, and Section~\ref{sec:simulation} characterizes the estimator itself over a far larger sample.

\subsection{Statistical Evaluation and PnP Baseline}
\label{sec:simulation}

To resolve the error distribution in detail and to benchmark against monocular PnP on identical observations, the geometric core of both nodes was transcribed into a reference implementation and exercised on synthetic views with exact ground truth. A $15 \times 15$~cm marker is observed by a modeled D435i: range noise follows the stereo relation $\sigma_z = z^2 \delta / (B f)$ with $B = 50$~mm and $f = 425$~px, corner localization carries 0.5~px of noise, and readings drop out at the printed boundary. The disparity accuracy is held at the raw D4 figure $\delta = 0.08$~px, since the deployed nodes apply no depth post-processing. The marker is taken as planar, unoccluded and decoded, so these figures characterize the estimator given a detection; the harness reproduces every entry from a fixed seed and is released with the source.

\begin{table}[htbp]
\caption{Depth-SVD Accuracy and PnP Baseline, 2000 Trials per Row%
\label{tab:sim}}
\begin{center}
\footnotesize
\setlength{\tabcolsep}{3pt}
\begin{tabular}{|c|c|r|r|r|r|r|r|r|}
\hline
\textbf{Rng} & \textbf{Ang} & \multicolumn{4}{c|}{\textbf{Range error (mm)}} & \multicolumn{2}{c|}{\textbf{Heading SD ($^\circ$)}} & \textbf{PnP} \\
\cline{3-8}
\textbf{(m)} & \textbf{($^\circ$)} & \textbf{mean} & \textbf{SD} & \textbf{max} & \textbf{CI$_{95}$} & \textbf{ours} & \textbf{PnP} & \textbf{flip} \\
\hline
1 & 0 & -8.5 & 1.9 & 17.3 & 0.08 & 2.53 & 3.72 & 35.2 \\
1 & 40 & -21.8 & 2.8 & 32.0 & 0.12 & 2.65 & 0.28 & 0.0 \\
2 & 0 & -34.1 & 7.6 & 72.7 & 0.33 & 9.71 & 5.23 & 33.6 \\
2 & 40 & -49.8 & 9.6 & 85.6 & 0.42 & 10.12 & 0.56 & 0.0 \\
3 & 0 & -75.3 & 16.3 & 149.4 & 0.71 & 31.05 & 6.40 & 37.1 \\
3 & 40 & -90.8 & 19.7 & 172.8 & 0.86 & 18.99 & 9.42 & 1.4 \\
\hline
\multicolumn{9}{l}{\footnotesize ``flip'': how often PnP picks the wrong ambiguity branch.}\\
\end{tabular}
\end{center}
\end{table}

Table~\ref{tab:sim} reports 2000 trials per condition. The range error is dominated by bias rather than spread: the minimum-depth rule is an extreme order statistic over some ninety candidates and reads about two standard deviations short, so the bias tracks $\sigma_z$ and grows as $z^2$. Enabling the SDK depth filters, $\delta = 0.02$~px, divides it by exactly four, to $-2.1$~mm at 1 m and $-18.9$~mm at 3 m, comparable to the field measurements in Table~\ref{tab:accuracy}, while tightening the fronto-parallel heading spread to under $1^\circ$ at 1 m and roughly $5^\circ$ at 3 m; this is the single most effective change available to a deployment. The heading comparison then separates by geometry: near fronto-parallel incidence, where the two PnP branches lie closest, the solver picks the wrong one in about a third of trials, whereas the depth-SVD estimate has no branch to pick, while at oblique incidence PnP is the more precise given exact intrinsics and exact marker size. Those two assumptions are where the difference lies, since a 2\% error in either biases the PnP range by 2\% of the standoff, 20 mm at 1 m rising to 60 mm at 3 m, whereas the depth-SVD range comes straight from the sensor and the marker size is never used; the same focal error shifts our heading by about half a degree at $40^\circ$ incidence, matching the $\epsilon \sin(2\alpha)/2$ estimate of Section~\ref{sec:rationale} to within the sampling error.

\subsection{Processing Latency and AMCL Convergence}

The full per-frame pipeline took 60 to 120 ms on the Raspberry Pi 4, of which ZBar detection accounted for 15 to 40 ms and the 270 spiral depth lookups for most of the remainder. At 30 fps this processes every second to fourth frame, ample for an event that occurs once per initialization. After injection, AMCL behaved as it does for any well-constrained initial pose, with particles collapsing onto the injected estimate within the first few LiDAR scan updates~\cite{b12}.

\subsection{Operating Constraints and Failure Modes}

Detection was reliable from 0.3 m to 3.0 m: below 0.3 m the marker overflows the field of view, and beyond 3.0 m ZBar decoding becomes unreliable as image resolution falls, though coarse estimates remained possible to 5 m. The 15 cm marker subtends roughly 70 px at 3 m and 42 px at 5 m in the 1920$\times$1080 color stream, bracketing the practical decoding limit. Viewing angles up to $\pm 45^\circ$ off the surface normal were accepted; beyond that, perspective distortion degrades detection and boundary depth artifacts grow.

Lighting was the dominant environmental constraint. Ordinary indoor illumination worked well, while ZBar failed in very dark conditions and direct sunlight through terminal windows introduced infrared interference with the active stereo projector. Neither extreme was common in the controlled airport environment, and systematic characterization across lighting remains for future work.

\section{Conclusion}
\label{sec:conclusion}

A depth-assisted QR code relocalization technique has been presented for ROS2 mobile robots operating in a pre-built 2D LiDAR map.
The two-phase design decouples a one-time supervised registration step from the runtime relocalization pipeline, which keeps site deployment simple.
SVD-based plane normal estimation recovers the heading from the deprojected point set, avoiding PnP solvers, the marker-size dependence they carry, and the two-fold planar ambiguity that makes them fragile on small fronto-parallel targets.
In airport terminal deployment on a retrofitted Tennant T7 floor scrubber, observed range error rose from 2--5 mm at 2 m to 25--50 mm at 5 m, with every one of roughly 20 trials converging and accepted by AMCL, at 60--120 ms latency on a Raspberry Pi 4. The Monte Carlo study reproduces that trend and adds the distributional detail and the PnP baseline.

The evaluation also makes the limitations precise. The method needs one QR code visible and decodable, confining it to 0.3--3.0 m and $\pm 45^\circ$, and brightness extremes hinder detection or depth. Heading precision scales with the ratio of depth noise to marker extent, holding to a few degrees across the envelope once depth filtering is enabled, which suits seeding AMCL rather than direct pose control; a larger marker raises it in proportion. The two bodies of evidence are complementary: the field trials establish behavior on real hardware, while the synthetic study offers exact ground truth and large samples against a modeled sensor.

Future work follows directly. An on-robot benchmark against ArUco or AprilTag PnP and against AMCL global localization, with a motion capture or total station reference, would replace both the tape measurements and the modeled noise. Distributing markers along a corridor would permit relocalization anywhere in it, directly addressing the symmetric corridor problem, and extension to outdoor environments with intermittent GPS is a further direction.

\section*{Declarations}

\textbf{Conflicts of interest.} The authors declare no conflicts of interest and the work received no external funding. The Tennant T7 platform was operated during the first author's prior industrial employment; no commercial entity influenced the design, analysis, or decision to publish, and no author holds a financial interest in the hardware evaluated.

\textbf{Data and code.} The nodes, evaluation harness and unit tests are at \url{https://github.com/manojkarnekar/cam_localization}, and every synthetic result reproduces from a fixed seed. Field results are reported at the granularity recorded during deployment; the robot and its raw logs remained with the operator.

\textbf{AI-assisted tools.} Generative AI tools assisted with language editing and with drafting parts of the evaluation harness. No experimental data was generated, altered or interpolated by such tools; every reported number derives from the field trials or the released harness, and all claims, code and final text were verified by the authors, who take full responsibility for the content.


\begin{thebibliography}{00}
\setlength{\itemsep}{0pt plus 0.2ex}

\bibitem{b1} S.~Thrun, W.~Burgard, and D.~Fox, \textit{Probabilistic Robotics}. Cambridge, MA, USA: MIT Press, 2005.

\bibitem{b2}
J.~Biswas and M.~Veloso, ``Episodic non-Markov localization: Reasoning about short-term and long-term features,'' in \textit{Proc. IEEE Int. Conf. Robot. Autom. (ICRA)}, 2014, pp.~3969--3974.

\bibitem{b3}
F.~Dellaert, D.~Fox, W.~Burgard, and S.~Thrun, ``Monte Carlo localization for mobile robots,'' in \textit{Proc. IEEE Int. Conf. Robot. Autom. (ICRA)}, vol.~2, 1999, pp.~1322--1328.

\bibitem{b4}
S.~Lowry \textit{et al.}, ``Visual place recognition: A survey,'' \textit{IEEE Trans. Robot.}, vol.~32, no.~1, pp.~1--19, Feb. 2016.

\bibitem{b5} E.~Olson, ``AprilTag: A robust and flexible visual fiducial system,'' in \textit{Proc. IEEE Int. Conf. Robot. Autom. (ICRA)}, 2011, pp.~3400--3407.

\bibitem{b6} S.~Garrido-Jurado, R.~Mu\~{n}oz-Salinas, F.~J.~Madrid-Cuevas, and M.~J.~Mar\'{\i}n-Jim\'{e}nez, ``Automatic generation and detection of highly reliable fiducial markers under occlusion,'' \textit{Pattern Recognit.}, vol.~47, no.~6, pp.~2280--2292, Jun. 2014.

\bibitem{b7}
G.~Schweighofer and A.~Pinz, ``Robust pose estimation from a planar target,'' \textit{IEEE Trans. Pattern Anal. Mach. Intell.}, vol.~28, no.~12, pp.~2024--2030, Dec. 2006.

\bibitem{b8}
V.~Lepetit, F.~Moreno-Noguer, and P.~Fua, ``EPnP: An accurate O(n) solution to the PnP problem,'' \textit{Int. J. Comput. Vis.}, vol.~81, no.~2, pp.~155--166, Feb. 2009.

\bibitem{b9}
J.~Brown, ``ZBar bar code reader,'' [Online]. Available: \url{http://zbar.sourceforge.net/}

\bibitem{b10}
H.~Zhang, C.~Zhang, W.~Yang, and C.-Y.~Chen, ``Localization and navigation using QR code for mobile robot in indoor environment,'' in \textit{Proc. IEEE Int. Conf. Robot. Biomimetics (ROBIO)}, 2015, pp.~2501--2506.

\bibitem{b11} D.~Fox, ``KLD-sampling: Adaptive particle filters,'' in \textit{Advances Neural Inf. Process. Syst. (NeurIPS)}, 2001, pp.~713--720.

\bibitem{b12}
S.~Macenski, F.~Mart\'{\i}n, R.~White, and J.~G.~Clavero, ``The Marathon 2: A navigation system,'' in \textit{Proc. IEEE/RSJ Int. Conf. Intell. Robots Syst. (IROS)}, 2020, pp.~2718--2725.

\bibitem{b13}
R.~Visvanathan \textit{et al.}, ``Mobile robot localization system using multiple ceiling mounted cameras,'' in \textit{Proc. IEEE SENSORS}, 2015, pp.~1--4.

\bibitem{b14}
J.~Tiemann, F.~Schweikowski, and C.~Wietfeld, ``Design of an UWB indoor-positioning system for UAV navigation in GNSS-denied environments,'' in \textit{Proc. Int. Conf. Indoor Position. Indoor Navig. (IPIN)}, 2015, pp.~1--7.

\bibitem{b15}
P.~Bahl and V.~N.~Padmanabhan, ``RADAR: An in-building RF-based user location and tracking system,'' in \textit{Proc. IEEE INFOCOM}, 2000, pp.~775--784.

\bibitem{b16} M.~A.~Fischler and R.~C.~Bolles, ``Random sample consensus: A paradigm for model fitting with applications to image analysis and automated cartography,'' \textit{Commun. ACM}, vol.~24, no.~6, pp.~381--395, Jun. 1981.

\bibitem{b17}
K.~S.~Arun, T.~S.~Huang, and S.~D.~Blostein, ``Least-squares fitting of two 3-D point sets,'' \textit{IEEE Trans. Pattern Anal. Mach. Intell.}, vol.~PAMI-9, no.~5, pp.~698--700, Sep. 1987.

\bibitem{b18}
R.~B.~Rusu, N.~Blodow, Z.~C.~Marton, and M.~Beetz, ``Close-range scene segmentation and reconstruction of 3D point cloud maps for mobile manipulation in domestic environments,'' in \textit{Proc. IEEE/RSJ Int. Conf. Intell. Robots Syst. (IROS)}, 2009, pp.~1--6.

\bibitem{b19}
L.~Keselman, J.~I.~Woodfill, A.~Grunnet-Jepsen, and A.~Bhowmik, ``Intel RealSense stereoscopic depth cameras,'' in \textit{Proc. IEEE Conf. Comput. Vis. Pattern Recognit. Workshops (CVPRW)}, 2017, pp.~1267--1276.

\bibitem{b20}
C.~Tomasi and R.~Manduchi, ``Bilateral filtering for gray and color images,'' in \textit{Proc. IEEE Int. Conf. Comput. Vis. (ICCV)}, 1998, pp.~839--846.

\bibitem{b21}
R.~A.~Newcombe \textit{et al.}, ``KinectFusion: Real-time dense surface mapping and tracking,'' in \textit{Proc. IEEE Int. Symp. Mixed Augmented Reality (ISMAR)}, 2011, pp.~127--136.

\bibitem{b22}
J.~Ku, A.~Harakeh, and S.~L.~Waslander, ``In defense of classical image processing: Fast depth completion on the CPU,'' in \textit{Proc. 15th Conf. Comput. Robot Vis. (CRV)}, 2018, pp.~16--22.

\end{thebibliography}
\end{document}